\documentclass[letterpaper,10pt,conference]{ieeeconf}
\IEEEoverridecommandlockouts
\usepackage{cite}
\usepackage{amsmath,amssymb,bm}
\usepackage{graphicx}
\usepackage{booktabs}
\usepackage{multirow}
\usepackage{siunitx}
\usepackage{url}
\usepackage{microtype}
\usepackage{stfloats}
\usepackage{cuted}

\newcommand{\vect}[1]{\bm{#1}}

\title{Hydrodynamics-Aware Sim-to-Real Direct-Thruster Control for Underwater Robots under Coupled Motion and Flow Disturbances}

\author{Jining Yang$^{1}$, Likang Song$^{2}$, Haodong Lu$^{3}$,
Hang Xu$^{2}$, Yanhe Tang$^{4}$, Dixia Fan$^{2}$%
\thanks{$^{1}$Columbia University, New York, NY, USA.}%
\thanks{$^{2}$Westlake University, Hangzhou, China.}%
\thanks{$^{3}$University of Toronto, Toronto, ON, Canada.}%
\thanks{$^{4}$Zhejiang University, Hangzhou, China.}%
}

\begin{document}
\maketitle
\thispagestyle{empty}
\pagestyle{empty}

\begin{strip}
\vspace{-18mm}
\centering
\includegraphics[width=\textwidth]{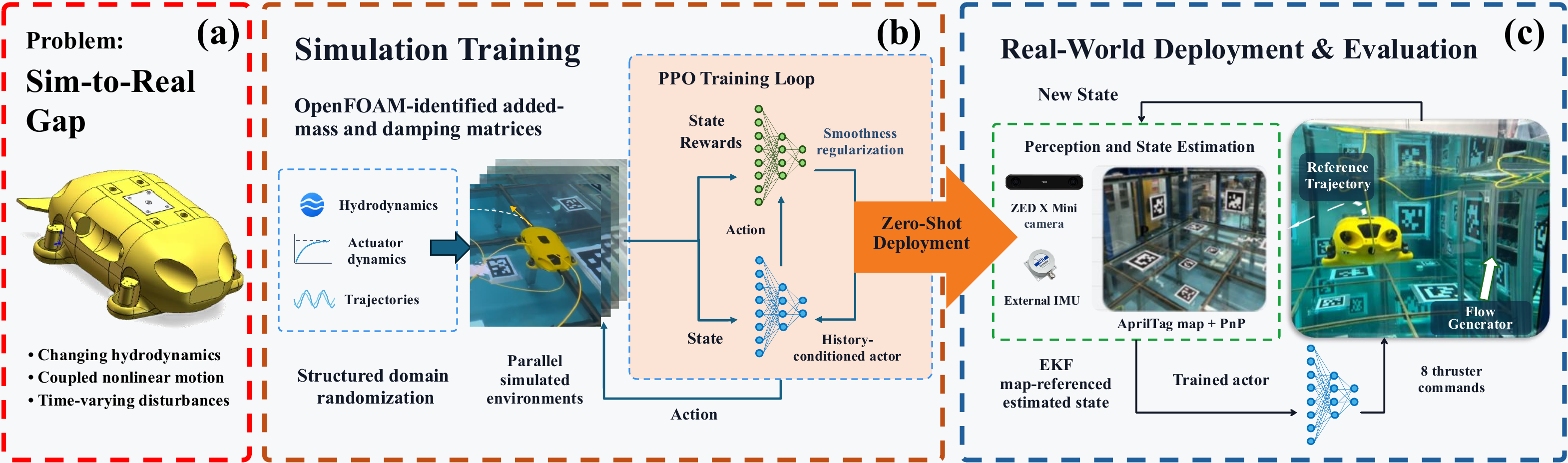}

\begin{minipage}{0.96\textwidth}
\footnotesize
\vspace{1em}
\refstepcounter{figure} 
\label{fig:workflow} 
\textbf{Fig.~\thefigure.}
Overview of the proposed sim-to-real framework. (a) The sim-to-real problem arises from changing hydrodynamics, coupled nonlinear motion, and time-varying disturbances. (b) Parallel simulation training combines OpenFOAM-identified added-mass and damping matrices, actuator dynamics, structured domain randomization, and trajectory variation. PPO trains a history-conditioned direct-thruster actor with temporal smoothness regularization. (c) The trained actor is deployed zero-shot on the physical vehicle using EKF-based map-referenced state estimates and outputs eight thruster commands in closed-loop trajectory-tracking experiments with the flow generator disabled or enabled.
\end{minipage}
\end{strip}

\begin{abstract}
Direct-thruster policies map feedback directly to actuator commands, making physical deployment sensitive to hydrodynamic mismatch, actuator dynamics, and partially observed flow disturbances. We present a sim-to-real direct-thruster policy for six-degree-of-freedom (6-DoF) underwater trajectory tracking. The policy conditions on recent state--action history and is trained with a computational-fluid-dynamics-informed relative-flow model, measured actuator dynamics, progressive dynamics randomization, and temporal command regularization. We evaluate the policy on a physical eight-thruster vehicle in eight held-out conditions comprising two trajectories, two reference speeds, and two flow settings. Across these conditions, the policy reduced position root-mean-square error by 24.1--57.4\% relative to a tuned fixed-gain proportional--integral--derivative (PID) baseline. Every trajectory--flow pair showed a larger absolute reduction at 0.25m/s than at 0.10m/s. In the recorded physical ablations, removing temporal history or dynamics randomization reduced completion in high-demand conditions, whereas removing command regularization increased temporal command variation. These results demonstrate direct-thruster sim-to-real tracking across coupled motion and spatially nonuniform flow using a single learned policy.
\end{abstract}

\section{Introduction}
Underwater trajectory tracking is affected by fluid inertia, nonlinear drag, cross-axis hydrodynamic responses, and actuator dynamics~\cite{fossen2021handbook}. Continuous motion through turns and depth changes places simultaneous demands on several degrees of freedom, while spatially varying flow changes the loads encountered along the path. Simulation-trained controllers must therefore remain usable when vehicle--fluid and actuator responses differ from their nominal models.

Prior underwater reinforcement-learning studies have demonstrated physical control and direct-thruster sim-to-real transfer~\cite{carlucho2018adaptive,cai2025learning,sufan2025swim4real}. The combined problem of continuous coupled-trajectory tracking, spatially nonuniform flow, actuator mismatch, and direct command generation remains insufficiently characterized through physical ablation. Conventional overactuated control architectures separate generalized-force control from allocation to individual actuators~\cite{johansen2013controlallocation}. Direct command generation removes this intervening allocation stage, so model mismatch directly affects individual thruster commands. 

To address this gap, we develop a history-conditioned policy that maps estimated state and trajectory-reference inputs directly to eight thruster commands. The policy is trained using a CFD-informed low-order relative-flow model, measured actuator characteristics, progressive dynamics randomization, staged curricula, and first- and second-order temporal command-difference regularization. We physically evaluate the resulting single policy on held-out racetrack and spatial Lissajous trajectories across two reference speeds and two flow settings. Five physical ablations characterize how the principal training components affect completion, tracking error, and command variation. Figure~\ref{fig:workflow} summarizes the training and physical-evaluation workflow.

\section{Related Work}

\subsection{Underwater Control and Sim-to-Real Transfer}

Reinforcement learning (RL) has been applied to underwater control~\cite{sola2022sac,lidtke2024turbulent,chu2025marinegym,meng2026odarrl}. Model predictive control (MPC) has also been studied for underwater trajectory tracking under external disturbances~\cite{yan2020mpc}. Carlucho et al. demonstrate adaptive low-level control on a physical vehicle~\cite{carlucho2018adaptive}. Cai et al. develop a rapidly trained direct-thruster policy for six-degree-of-freedom autonomous underwater vehicle (AUV) control and demonstrate zero-shot transfer in physical station-keeping and disturbance-rejection experiments~\cite{cai2025learning}. Swim4Real reports physical 6-DoF control using deep RL~\cite{sufan2025swim4real}. Recent preprints separately investigate fast 6-DoF position-policy training~\cite{tuncay2025fast} and zero-shot velocity control~\cite{fosso2025sim2swim}. Chaffre et al. combine learned adaptive control parameters with a model-based architecture and evaluate transfer under current disturbance on a physical platform~\cite{chaffre2025simtoreal}.

\subsection{Hydrodynamic Modeling and Dynamics Randomization}

Hydrodynamic models for underwater vehicles commonly follow the marine-craft formulation, which combines rigid-body and added-mass inertia, Coriolis and centripetal effects, hydrodynamic damping, and hydrostatic restoring forces~\cite{fossen2021handbook}. Vehicle-specific coefficients can be identified through experiments, captive tests, or CFD~\cite{lack2019experimental,castillozamora2021miniauv,safari2022hydrodynamic,ittc2024captive}. Using OpenFOAM, Li et al. identify surge, sway, heave, and yaw hydrodynamics of the BlueROV2 and compare predicted loads with experimental measurements~\cite{li2020hydrodynamic}.

A remaining issue is the structure of the hydrodynamic model used during training. More broadly, sim-to-real studies show that higher simulator fidelity is not universally beneficial across tasks~\cite{truong2023rethinking}. Cai et al., for example, approximate drag using an inertia-equivalent rectangular prism~\cite{cai2025learning}. The CORAL-AUV preprint compares equivalent-inertia-box and diagonal system-identification drag models with neural surrogate drag models fitted to steady-state OpenFOAM data, reporting improved transfer in its evaluated tasks~\cite{roche2026coral}. This distinction is important because parameter randomization can vary coefficients within a model~\cite{peng2018dynamics} but cannot introduce interactions excluded by its structure.

Dynamics randomization provides a complementary approach to model uncertainty~\cite{peng2018dynamics,chebotar2019simopt,ramos2019bayessim,wada2022fixedwing}. For AUVs, Lu et al. propose data-informed randomization that reduces simulation--reality trajectory mismatch and learns a mapping between control signals across domains~\cite{lu2023datainformed}.

\subsection{Temporal Context and Command Regularization}

Temporal context helps policies act under partial observability~\cite{heess2015memory}. In legged locomotion, Rapid Motor Adaptation (RMA) infers latent environmental factors from state--action history~\cite{kumar2021rma}. Action regularization separately shapes command variation: Conditioning for Action Policy Smoothness (CAPS) regularizes temporal and spatial action differences, and Gradient-based CAPS (Grad-CAPS) penalizes action gradients~\cite{mysore2021caps,lee2024gradcaps}.

\section{System and Tracking Task}

\subsection{Vehicle and Reference}

The vehicle has a measured mass of \SI{11.301}{kg} and a displaced volume of \SI{0.011541}{m^3}. Four vertical and four horizontal thrusters provide 6-DoF control.

At policy time $t_k$, the reference is
\begin{equation}
\vect{r}_k=
\left(
\vect{p}_{d},
\vect{q}_{d},
\vect{v}_{d},
\vect{\omega}_{d},
\dot{\vect{v}}_{d}
\right)_k.
\end{equation}
Here $\vect{p}_d$, $\vect{q}_d$, $\vect{v}_d$, $\vect{\omega}_d$, and $\dot{\vect{v}}_d$ denote the desired position, attitude quaternion, linear velocity, angular velocity,
and linear acceleration, respectively.

The position reference moves continuously, desired yaw follows the horizontal path tangent, and desired roll and pitch remain at zero. The task therefore combines position and yaw tracking with roll and pitch stabilization on a 6-DoF vehicle.

During deterministic deployment, the learned controller maps the observation directly to eight normalized thruster commands,
\begin{equation}
\vect{a}_k=\tanh\!\left(\vect{\mu}_\theta(\vect{o}_k)\right)\in[-1,1]^8.
\end{equation}

Here $\vect{o}_k$ is the actor observation and $\vect{\mu}_\theta$ is the mean output of the policy parameterized by $\theta$.

\subsection{State Estimation}

The onboard state is estimated by an extended Kalman filter (EKF) that combines ZED visual--inertial odometry (VIO) for relative motion, mapped AprilTag detections with Perspective-n-Point (PnP) estimation for absolute pose~\cite{olson2011apriltag}, and angular-rate measurements from an external inertial measurement unit (IMU). The resulting map-referenced state is shared by the PID and learned controllers.


\section{Hydrodynamic Training Environment}

\subsection{Relative-Flow Dynamics}
\label{sec:dynamics}

We simulate 6-DoF vehicle dynamics in Isaac Lab/PhysX using a CFD-informed low-order relative-flow model. Let $\boldsymbol{\nu}=[\mathbf{v}_b^\top,\boldsymbol{\omega}_b^\top]^\top$ denote the body velocity and let $\mathbf{R}_{wb}$ denote the body-to-world rotation matrix. For the prescribed world-frame current $\mathbf{v}_{c,w}$, define
\begin{equation}
\boldsymbol{\nu}_c=
\begin{bmatrix}
\mathbf{R}_{wb}^{\top}\mathbf{v}_{c,w}\\
\mathbf{0}
\end{bmatrix},
\qquad
\boldsymbol{\nu}_r=\boldsymbol{\nu}-\boldsymbol{\nu}_c .
\label{eq:relative_velocity}
\end{equation}
Following the relative-flow marine-craft formulation~\cite{fossen2021handbook,fossenMarineCraftModel}, the simulated dynamics are
\begin{equation}
\begin{aligned}
(\mathbf{M}_{RB}+\mathbf{M}_A)\dot{\boldsymbol{\nu}}
={}&
\boldsymbol{\tau}_a+\boldsymbol{\tau}_s
-\mathbf{C}_{RB}(\boldsymbol{\nu})\boldsymbol{\nu}\\
&-\mathbf{C}_A(\boldsymbol{\nu}_r)\boldsymbol{\nu}_r
-\mathbf{D}_L\boldsymbol{\nu}_r\\
&-\mathbf{D}_Q
\bigl(|\boldsymbol{\nu}_r|\odot\boldsymbol{\nu}_r\bigr)
+\mathbf{M}_A\dot{\boldsymbol{\nu}}_c .
\end{aligned}
\label{eq:dynamics}
\end{equation}

Here $\mathbf{M}_{RB}$ and $\mathbf{M}_A$ denote rigid-body and added-mass inertia, $\mathbf{C}_{RB}$ and $\mathbf{C}_A$ are the corresponding Coriolis terms, and $\mathbf{D}_L$ and $\mathbf{D}_Q$ are the linear- and quadratic-damping matrices, respectively. The CFD-informed $\mathbf{M}_A$, $\mathbf{D}_L$, and $\mathbf{D}_Q$ retain cross-axis responses identifiable from the prescribed CFD excitations. $\boldsymbol{\tau}_a$ is the eight-thruster wrench, while $\boldsymbol{\tau}_s$ contains buoyancy and restoring effects.

Physics runs at \SI{100}{Hz} and the policy at \SI{25}{Hz}, with actuator dynamics and hydrodynamic loads evaluated at each physics step.

\subsection{CFD-Based Hydrodynamics and Measured Propulsion}
\label{sec:cfd_propulsion}

OpenFOAM simulations provide the nominal hydrodynamic coefficients; the underlying finite-volume software framework is described by Weller et al.~\cite{weller1998openfoam}. For each single-axis excitation $\nu_j$, all six wrench channels are fitted as
\begin{equation}
\begin{aligned}
\widetilde{\tau}_i^{(j)}
\simeq{}&
-\widehat{M}_{A,ij}\dot{\nu}_j
-\widehat{D}_{L,ij}\nu_j\\
&-\widehat{D}_{Q,ij}|\nu_j|\nu_j.
\end{aligned}
\label{eq:cfd_identification}
\end{equation}
For $i,j=1,\ldots,6$, the quantity $\widetilde{\tau}_i^{(j)}$ denotes the hydrodynamic wrench in channel $i$ produced by excitation of velocity component $j$, and hats denote fitted coefficients.

\begin{figure}[h]
\centering
\includegraphics[width=\columnwidth]{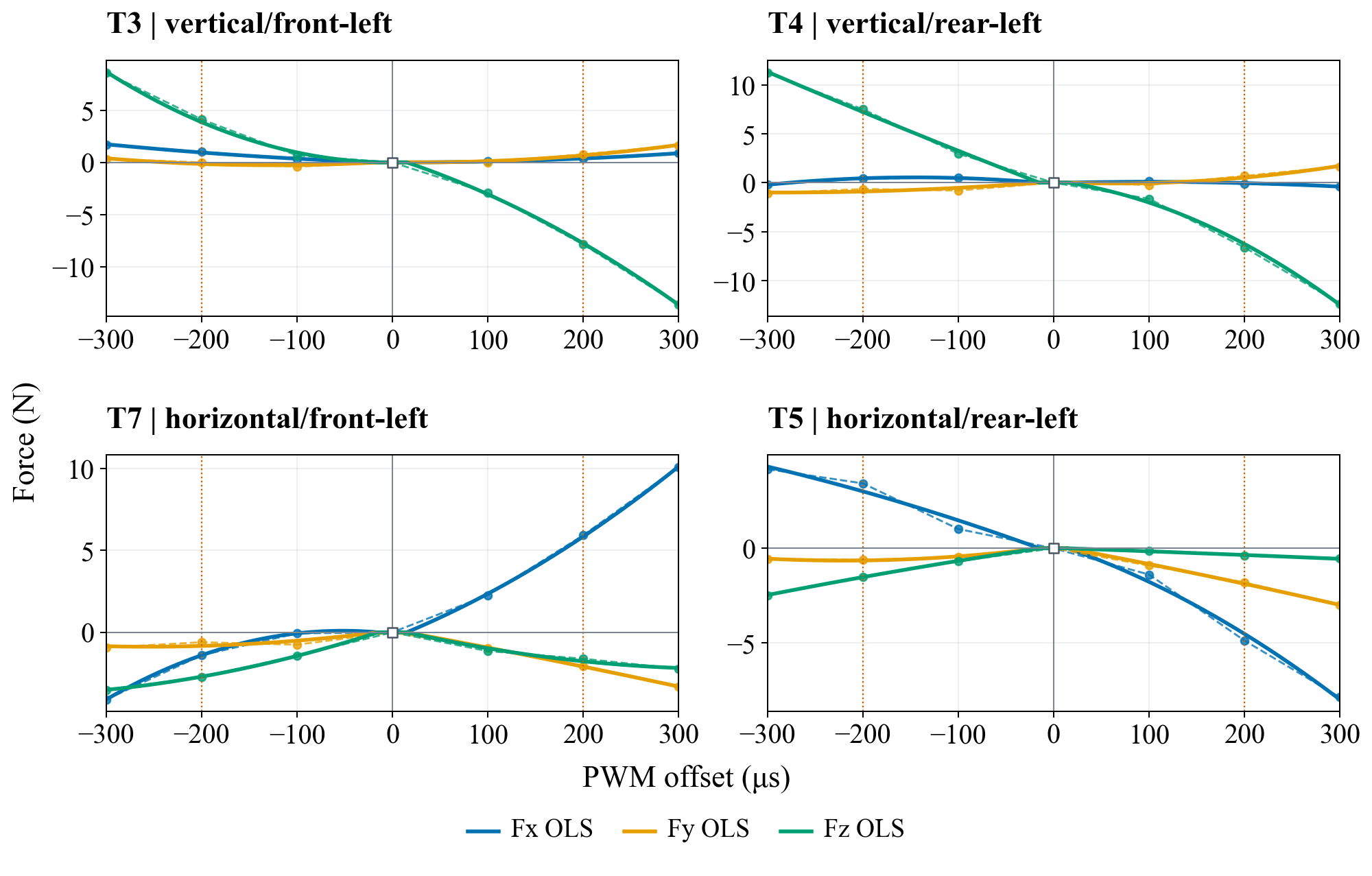}
\caption{Forward and reverse command-to-force curves are fitted separately to capture thrust asymmetry. Only the left-side thruster curves are shown due to the vehicle's left-right symmetric thruster layout.}
\label{fig:actuator_map}
\end{figure}

Measured propulsion is represented by a command-to-force map $\mathbf{f}_i(a_i)$ that includes PWM conversion, forward/reverse asymmetry, and deadband. Thruster response and the resulting body wrench are modeled as
\begin{equation}
\begin{aligned}
T\dot{\overline{\mathbf{F}}}_{i,b}
+\overline{\mathbf{F}}_{i,b}
&=\mathbf{f}_i\bigl(a_i(t-d)\bigr),\\
\boldsymbol{\tau}_a
&=\sum_{i=1}^{8}
\begin{bmatrix}
\mathbf{F}_{i,b}\\
\mathbf{r}_i\times\mathbf{F}_{i,b}
\end{bmatrix},
\end{aligned}
\label{eq:measured_propulsion}
\end{equation}
Here $\overline{\mathbf{F}}_{i,b}$ denotes the filtered body-frame force of thruster $i$, $\mathbf{F}_{i,b}$ denotes the force applied to the vehicle, and $\mathbf{r}_i$ is the thruster position relative to the vehicle reference point. The parameters $\tau_{delay}$ and $T$ denote command delay and actuator time constant, respectively. Figure~\ref{fig:actuator_map} shows the measured static characteristics used in $\mathbf{f}_i$.

\subsection{Progressive Domain Randomization}
\label{sec:domain_randomization}

Hydrodynamic and actuator parameters are sampled at episode reset to introduce persistent model mismatch:
\begin{equation}
\begin{aligned}
\mathbf{D}_L'&=s_L\mathbf{D}_L,
&
\mathbf{D}_Q'&=s_Q\mathbf{D}_Q,\\
\mathbf{M}_A'
&=\boldsymbol{\Lambda}_A\mathbf{M}_A\boldsymbol{\Lambda}_A,
&
\mathbf{F}_{i,b}
&=\gamma g_i\overline{\mathbf{F}}_{i,b}.
\end{aligned}
\label{eq:model_randomization}
\end{equation}

Here $s_L$ and $s_Q$ are sampled scaling factors for linear and quadratic damping, $\boldsymbol{\Lambda}_A$ applies DoF-specific added-mass scaling, $g_i$ models per-thruster gain variation, and $\gamma$ represents shared propulsion attenuation. Nominal propulsion corresponds to $g_i=\gamma=1$. The parameters $s_L$ and $s_Q$ scale their respective matrices as a whole. All sampled parameters remain fixed within each episode.

The current is modeled as a bounded, temporally correlated 3-D disturbance whose mean, magnitude, and fluctuation level vary across episodes. The curriculum progressively increases current magnitude and variability, hydrodynamic uncertainty, and thruster-gain variation. Rigid-body mass, inertia, displaced volume, and center-of-mass and center-of-buoyancy geometry remain fixed.

\section{History-Conditioned Direct-Thruster Policy}


\subsection{Network and Action Distribution}

We train the policy with PPO~\cite{schulman2017ppo} in Isaac Lab~\cite{mittal2025isaaclab}, using RSL-RL~\cite{schwarke2025rslrl} for policy optimization and extending the parallel underwater-control framework of isaac-auv-env~\cite{cai2025learning}.

The actor and critic are exponential-linear-unit multilayer perceptrons (MLPs)  with hidden widths $512$--$256$--$128$. The actor receives the 114-dimensional observation in Table~\ref{tab:actor_input}, including four causal state--action history samples spanning \SI{160}{ms} at \SI{25}{Hz} to provide temporal context under partial observability. During training, the critic additionally receives 60 simulator-only dimensions.

\begin{table}[h]
\centering
\caption{Actor input structure. Field dimensions are per sample;
a dash denotes an omitted field.}
\label{tab:actor_input}
\footnotesize
\setlength{\tabcolsep}{3pt}
\begin{tabular}{@{}p{0.55\columnwidth}cc@{}}
\toprule
Input component & Current & Prior \\
\midrule
Position error & 3 & 3 \\
Target linear velocity & 3 & -- \\
Linear-velocity error & 3 & 3 \\
Attitude-error quaternion & 4 & 4 \\
Measured angular velocity & 3 & -- \\
Target angular velocity & 3 & -- \\
Target linear acceleration & 3 & -- \\
Angular-velocity error & -- & 3 \\
Previous policy command & 8 & 8 \\
\midrule
Dimensions per sample & 30 & 21 \\
Number of samples & 1 & 4 \\
Total dimensions & 30 & 84 \\
\midrule
\multicolumn{3}{@{}p{\columnwidth}@{}}{\textbf{Total actor input:}
$30+4\times21=114$ dimensions} \\
\bottomrule
\end{tabular}
\end{table}

The stochastic policy samples a latent action from a diagonal Gaussian and maps it to
eight bounded thruster commands:
\begin{equation}
\begin{split}
\vect{z}_k &\sim \mathcal{N}\!\left(
\vect{\mu}_{\theta}(\vect{o}_k),
\operatorname{diag}(\vect{\sigma}^{2})\right),\\
\vect{u}_k &= \tanh(\vect{z}_k).
\end{split}
\end{equation}
Here $\vect{z}_k$ is the latent Gaussian action, $\vect{\mu}_\theta(\vect{o}_k)$ is its policy-dependent mean, and $\vect{\sigma}$ is the corresponding standard-deviation vector. PPO log probabilities account for the $\tanh$ transformation, while deterministic deployment uses $\vect{a}_k=\tanh(\vect{\mu}_{\theta}(\vect{o}_k))$.

The actor and critic use fixed Adam learning rates of $3\times10^{-4}$. To limit abrupt policy changes during curriculum transitions, actor updates for a rollout are stopped when the minibatch-averaged Kullback--Leibler divergence $D_{\mathrm{KL}}(\pi_{\mathrm{old}}\Vert\pi_\theta)$ exceeds $0.015$, where $\pi_{\mathrm{old}}$ denotes the pre-update policy; critic optimization continues. Gradient norms are clipped to $1.0$.

\subsection{Task Reward}

The task reward combines position, attitude, linear-velocity, and angular-velocity tracking errors. Small position and attitude deadbands suppress unnecessary corrections near the reference:
\begin{equation}
\begin{aligned}
e_p &= [\|\vect{p}_d-\vect{p}\|_2-\epsilon_p]_+,\\
e_v &= \|\vect{v}_{d,b}-\vect{v}_b\|_2,\\
e_\omega &= \|\vect{\omega}_{d,b}-\vect{\omega}_b\|_2,\\
\vect{\eta} &=
[\phi,\ \vartheta,\ \operatorname{wrap}_{[-\pi,\pi]}(\psi-\psi_d)]^\top,\\
d_j &= [|\eta_j|-\epsilon_R]_+,\qquad j=1,2,3,
\end{aligned}
\end{equation}
Here $[x]_+=\max(x,0)$, $\phi$, $\vartheta$, and $\psi$ denote roll, pitch, and yaw, and the subscript $b$ denotes quantities expressed in the body frame. The parameters $\epsilon_p=\SI{0.02}{m}$ and $\epsilon_R=\pi/180$ are the position- and attitude-error deadband thresholds, respectively; errors within these deadbands are treated as zero by the corresponding reward terms.

Tracking terms combine a bounded Cauchy precision score, $C(x;s)=[1+(x/s)^2]^{-1}$, with the normalized Huber recovery score
\begin{equation}
H(x)=1-\frac{h(x/\delta)}{\zeta/\delta-1/2},
\qquad
h(y)=
\begin{cases}
\frac{1}{2}y^2, & y\leq 1,\\
y-\frac{1}{2}, & y>1,
\end{cases}
\end{equation}
for $x\geq0$. We use $\delta=\pi/18$, $\zeta=\pi/3$, and attitude precision scale $s_R=\pi/72$.
The normalization gives $H(0)=1$ and $H(\zeta)=0$; errors larger than $\zeta$ yield negative recovery values.

The per-step reward is
\begin{equation}
r_k=r_p+r_R+r_v+r_\omega
-0.010\|\vect{u}_k\|_2^2-\mathbb{I}_{\mathrm{term},k},
\label{eq:task_reward}
\end{equation}
where $\mathbb{I}_{\mathrm{term},k}$ indicates boundary termination and
\begin{equation}
\begin{aligned}
r_p &=0.10C(e_p;0.50)+0.25C(e_p;0.08),\\
r_R &=\frac{1}{3}\sum_{j=1}^{3}
\left[0.25H(d_j)+0.25C(d_j;s_R)\right],\\
r_v &=0.10C(e_v;0.08),\\
r_\omega &=0.03C(e_\omega;0.30)+0.02C(e_\omega;0.15).
\end{aligned}
\end{equation}
Broad and narrow tracking terms jointly encourage recovery and precision, while the quadratic command penalty discourages unnecessary actuator effort.

\subsection{Smoothness-Regularized Actor Objective}

Inspired by CAPS~\cite{mysore2021caps} and Grad-CAPS~\cite{lee2024gradcaps}, we regularize temporal variation of deterministic thruster commands in the actor objective. The aim is to discourage rapid command changes associated with actuator chatter while preserving the ability to correct tracking errors. Tracking accuracy and command variation are evaluated separately because their responses to regularization need not coincide.

The current actor is evaluated on consecutive stored observations to obtain
deterministic commands $\vect{a}_k$, $\vect{a}_{k-1}$, and
$\vect{a}_{k-2}$. We penalize their first- and second-order temporal
differences:
\begin{equation}
\begin{aligned}
L_{\mathrm{rate}}
&=
\mathbb{E}_{k\in\mathcal{V}}
\left[
\frac{
\|\vect{a}_k-\vect{a}_{k-1}\|_2
}{
\sqrt{m}\,\Delta t\,s_1
}
\right],\\
L_{\mathrm{curv}}
&=
\mathbb{E}_{k\in\mathcal{V}}
\left[
\frac{
\|\vect{a}_k-2\vect{a}_{k-1}+\vect{a}_{k-2}\|_2
}{
\sqrt{m}\,\Delta t^2\,s_2
}
\right].
\end{aligned}
\end{equation}

Here $m=8$ is the action dimension, $\Delta t=0.04$~s is the policy period, and $\mathcal{V}$ contains indices for which $k$, $k-1$, and $k-2$ belong to the same episode. We use the nominal actuator time constant $T=0.04$~s to set the normalization scales to $s_1=2/T=50~\mathrm{s}^{-1}$ and $s_2=4/T^2=2500~\mathrm{s}^{-2}$.

The complete actor loss is
\begin{equation}
\begin{split}
L_{\mathrm{actor}}={}&L_{\mathrm{PPO}}^{\mathrm{clip}}
-0.002\,\mathbb{E}_{k\in\mathcal{B}}
\left[\mathcal{H}\!\left(\pi_{\theta}(\cdot\mid\vect{o}_k)\right)\right]\\
&+3L_{\mathrm{rate}}+10L_{\mathrm{curv}},
\end{split}
\label{eq:actor_loss}
\end{equation}
where $\mathcal{B}$ denotes the PPO minibatch and $\mathcal{H}(\pi_\theta)$ denotes the policy entropy. We use PPO clipping parameter $0.2$, entropy weight $0.002$, and smoothness weights $3$ and $10$ for the first- and second-order penalties, respectively.

Table~\ref{tab:training_curricula} summarizes the trajectory and disturbance curricula used for the Full Policy.

\begin{table*}[t]
\centering
\caption{Training curricula of the Full Policy. Earlier trajectory levels remain active.}
\label{tab:training_curricula}
\footnotesize
\setlength{\tabcolsep}{7pt}
\renewcommand{\arraystretch}{1.12}
\begin{tabular}{@{}lcccc@{}}
\toprule
Parameter & Stage 0 & Stage 1 & Stage 2 & Stage 3 \\
\midrule
\multicolumn{5}{@{}l}{\textbf{Trajectory curriculum}} \\
Starting policy step
& 0 & 6400 & 19200 & 38400 \\
Completed PPO updates at transition
& 0 & 50 & 150 & 300 \\
Maximum surge sine peak speed (\si{m/s})
& 0.10 & 0.20 & 0.40 & 0.50 \\
Maximum sway sine peak speed (\si{m/s})
& 0.10 & 0.20 & 0.25 & 0.25 \\
Maximum heave sine peak speed (\si{m/s})
& 0.10 & 0.20 & 0.30 & 0.30 \\
Lateral traveling-sine speed range (\si{m/s})
& 0.10 & 0.10 & $[0.04,0.30]$ & $[0.015,0.30]$ \\
Vertical traveling-sine speed range (\si{m/s})
& 0.05 & $[0.05,0.10]$ & $[0.05,0.10]$ & $[0.025,0.10]$ \\
Traveling-sine wave counts
& 1 & 1 & $\{1,2\}$ & $\{1,2,3\}$ \\
\midrule
\multicolumn{5}{@{}l}{\textbf{Disturbance curriculum}} \\
Starting policy step
& 0 & 12800 & 25600 & 44800 \\
Completed PPO updates at transition
& 0 & 100 & 200 & 350 \\
Horizontal current maximum (\si{m/s})
& 0 & 0.020 & 0.040 & 0.060 \\
Vertical current maximum (\si{m/s})
& 0 & 0.005 & 0.010 & 0.015 \\
Current variation standard-deviation parameter (\si{m/s})
& 0 & 0.0025 & 0.0050 & 0.0100 \\
Linear-damping randomization log standard deviation
& 0 & 0.040 & 0.070 & 0.100 \\
Quadratic-damping randomization log standard deviation
& 0 & 0.050 & 0.100 & 0.150 \\
Added-mass randomization log standard deviation
& 0 & 0.025 & 0.050 & 0.100 \\
Individual thruster gain range
& 1 & $[0.975,1.025]$ & $[0.950,1.050]$ & $[0.925,1.075]$ \\
Common thruster gain range
& 1 & $[0.95,1.00]$ & $[0.90,1.00]$ & $[0.85,1.00]$ \\
Actuator time-constant range (\si{s})
& \multicolumn{4}{c}{$[0.032,0.048]$} \\
\bottomrule
\end{tabular}
\end{table*}

\section{Experimental Design}

\subsection{Pool and Held-Out Tracking Tasks}

Physical experiments are conducted in a $5.42\times3.75\times1.0$~m water tank. The physical evaluation introduces conditions outside the training distribution. The flow generator produces an approximately \SI{0.3}{m/s} outlet jet and a spatially nonuniform recirculating flow field, compared with horizontal currents up to \SI{0.06}{m/s} during training. 

To reduce actuation aggressiveness for safety in the confined tank, all learned policies use a deployment-time command scaling of $\vect{a}^{\mathrm{dep}}_k=0.8\vect{a}_k$. This reduces the available command range relative to training. The actor runs at \SI{25}{Hz}, and each deployed action is held over two \SI{50}{Hz} pulse-width-modulation (PWM) frames, with $\mathrm{PWM}=1500+250a^{\mathrm{dep}}~[\mu\mathrm{s}]$.

Physical evaluation uses two reference trajectories not encountered during training. The racetrack (RT) remains at fixed depth and consists of straight segments connected by turns, while the spatial Lissajous (SL) trajectory simultaneously varies horizontal direction and depth and introduces stronger multi-axis coupling. Desired roll and pitch remain at zero for both tasks. Each trajectory is evaluated with the flow generator disabled (S) and enabled (F). Conditions are denoted by trajectory--flow--speed, e.g., RT-F-0.25.

Each trajectory is traversed at constant reference linear speed,
\begin{equation}
\|\vect{v}_{d}(t)\|_2
\in
\{0.10,0.25\}\ \mathrm{m/s}.
\end{equation}
The two speeds use the same trajectory geometry, increasing acceleration and hydrodynamic demand without changing the intended path.

\subsection{Controllers and Ablation Scope}
The physical evaluation compares \emph{Full Policy}, a tuned fixed-gain PID baseline, and five learned variants. \emph{No History} removes the temporal-history input. \emph{No DR} disables all domain randomization (DR). \emph{No Smoothness} removes the temporal smoothness regularization in the actor objective. \emph{No Thrust DR} disables thruster randomization.

\emph{Fixed Hydroparameters} uses a fixed reference-speed factor in the damping calculation. In \emph{Full Policy}, the nominal matrices are constant and quadratic damping depends on the instantaneous relative velocity through $|\boldsymbol{\nu}_r|\odot\boldsymbol{\nu}_r$. For a translational velocity component $\nu_{r,j}$, the fixed-factor approximation replaces $|\nu_{r,j}|\nu_{r,j}$ with $v_{\mathrm{ref}}\nu_{r,j}$, where $v_{\mathrm{ref}}=\SI{0.175}{m/s}$. Its contribution to wrench channel $i$ is then
\begin{equation}
\tau_{D,i}^{(j)}
=-\bigl(D_{L,ij}+D_{Q,ij}v_{\mathrm{ref}}\bigr)\nu_{r,j}.
\end{equation}
This produces a fixed effective damping coefficient while retaining dependence on the instantaneous relative velocity. The ablation therefore examines the treatment of speed dependence in damping and is distinct from disabling domain randomization.

Each reported controller--condition cell contains one physical trial ($n=1$), and each learned-controller variant is represented by one training seed. The results are therefore descriptive comparisons of the recorded trials rather than estimates of deployment success probability. A trial is complete when it traverses the full reference-progress analysis interval; otherwise it is marked as failed. The ablations are examined through their recorded completion, tracking error, and command behavior.

\subsection{Evaluation Metrics}

The primary tracking metric is position root-mean-square error (RMSE) referenced to the onboard state estimate:
\begin{equation}
E_p= \sqrt{\frac{1}{N}\sum_{k=1}^{N} \|\hat{\vect{p}}_k-\vect{p}_{d,k}\|_2^2}.
\end{equation}
Here $N$ is the number of valid samples and $\hat{\vect{p}}_k$ is the onboard estimated position. Attitude error, when inspected as a diagnostic, is the geodesic angle between the estimated and target orientations.

Linear-velocity RMSE is computed analogously from the body-frame error $\hat{\vect{v}}_{b,k}-\vect{v}_{d,b,k}$. Unless stated otherwise, tracking and command metrics use the common reference-progress interval from \SI{2}{m} to \SI{17}{m}. The interval removes launch and terminal transients and provides \SI{15}{m} of reference progress for every completed trial; reference progress is obtained by integrating the commanded path speed.

The final normalized deployment commands are denoted by $\vect{a}^{\mathrm{dep}}(t)$. Their mean squared-command cost is
\begin{equation}
U_2=\frac{1}{8T_u}
\int_{\mathcal{I}_u}\|\vect{a}^{\mathrm{dep}}(t)\|_2^2\,dt,
\end{equation}
where $\mathcal{I}_u$ is the set of valid held-command intervals and $T_u$ is their total duration. Commands are held from their timestamps for at most \SI{0.15}{s}; invalid gaps are excluded.

For command variation, the held-command sequence is sampled on a common \SI{10}{Hz} grid so that all trials use identical comparison timestamps despite logging jitter and short gaps:
\begin{equation}
C_{\mathrm{TV},10}=
\frac{1}{8T_{\mathcal{E}}}
\sum_{\ell\in\mathcal{E}}
\|\vect{a}^{\mathrm{dep}}(t_{\ell+1})-\vect{a}^{\mathrm{dep}}(t_\ell)\|_1,
\end{equation}
where $t_{\ell+1}-t_\ell=\SI{0.1}{s}$, $\mathcal{E}$ contains valid consecutive grid edges, and $T_{\mathcal{E}}=\sum_{\ell\in\mathcal{E}}(t_{\ell+1}-t_\ell)$.

\section{Results}
\subsection{Full Policy and PID}

\begin{figure}[t]
\centering
\includegraphics[width=\columnwidth]{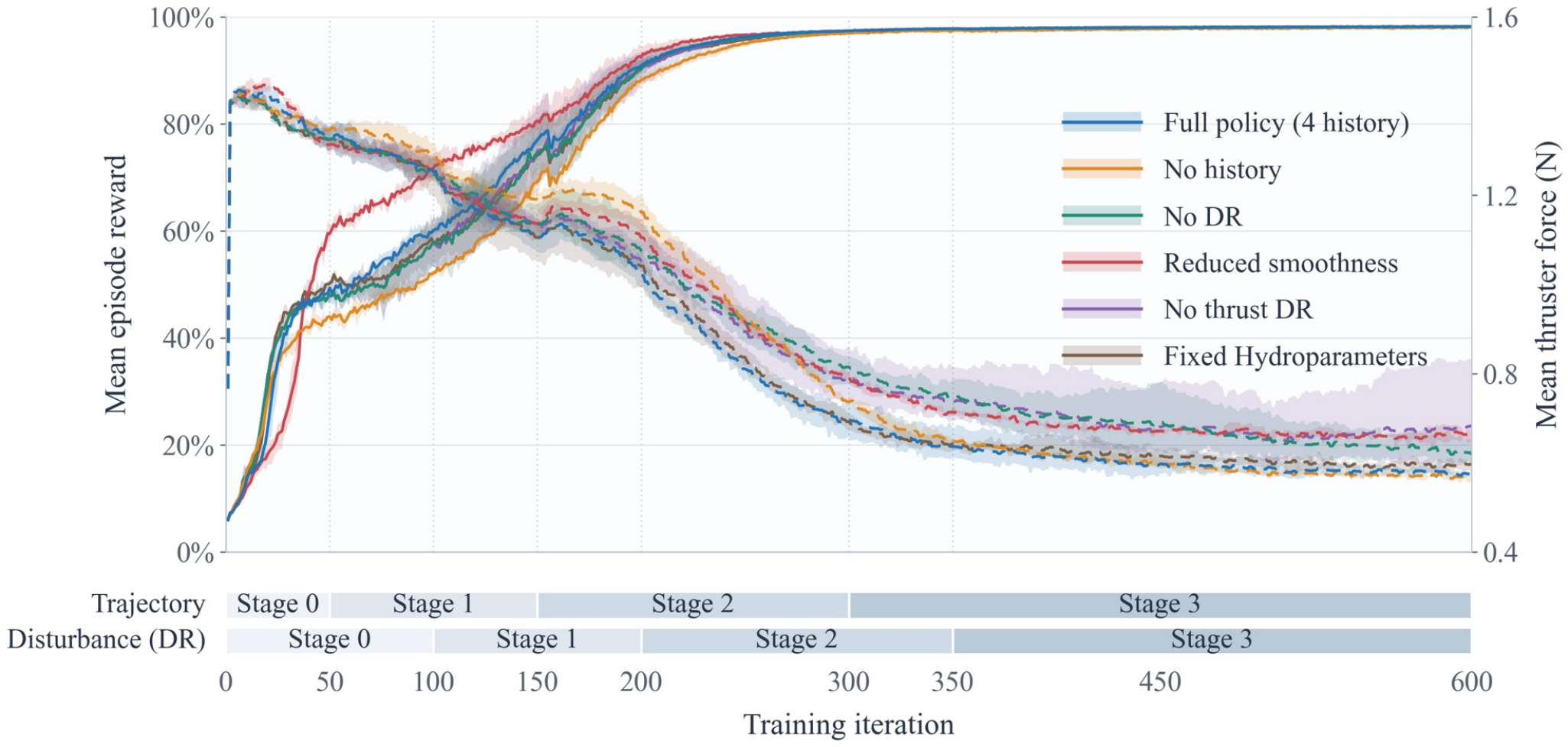}
\caption{Training reward and mean thruster-force magnitude across curriculum stages. Curves show the mean across three training seeds, with shaded minimum--maximum ranges.}
\label{fig:training_traces}
\end{figure}

Figure~\ref{fig:training_traces} shows the reward and mean thruster-force magnitude across the staged trajectory and disturbance curricula.

\begin{figure}[t]
\centering
\includegraphics[width=0.98\columnwidth]{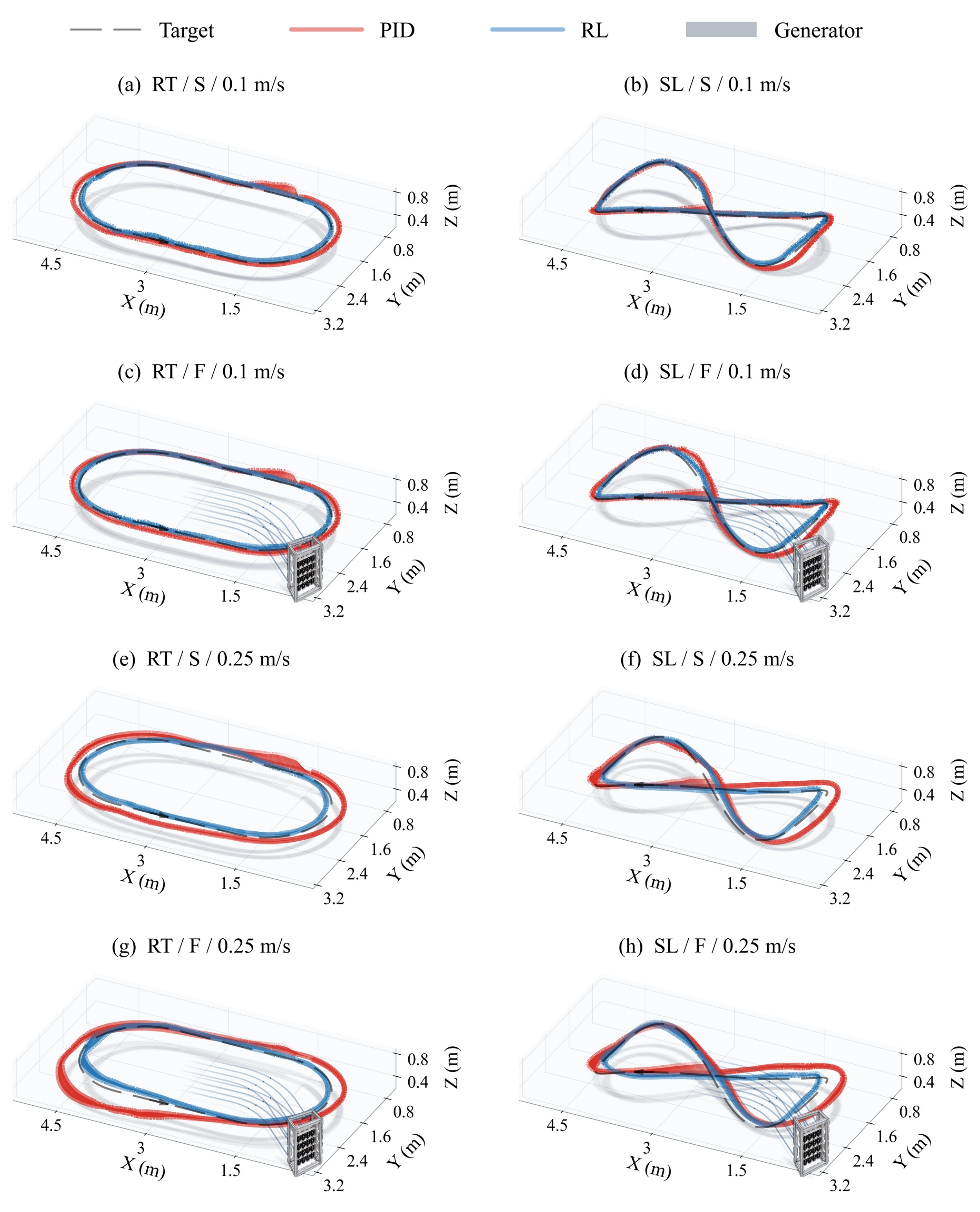}
\caption{Recorded PID and Full Policy trajectories across the eight trajectory--flow--speed conditions.}
\label{fig:tracking_trajectories}
\end{figure}

Figure~\ref{fig:tracking_trajectories} compares the recorded trajectories. \emph{Full Policy} produced lower position error than the tuned fixed-gain PID baseline in all eight recorded trials and lower error in most velocity and attitude comparisons.

\textbf{Position tracking.}
\emph{Full Policy} reduced position RMSE by 2.24--11.38~cm, corresponding to 24.1--57.4\% relative to PID, across all eight evaluated conditions. For every trajectory--flow pair, the absolute reduction was larger at \SI{0.25}{m/s} than at \SI{0.10}{m/s}.

\textbf{Velocity tracking.}
The two controllers produced comparable linear-velocity RMSE at \SI{0.10}{m/s}. At \SI{0.25}{m/s}, \emph{Full Policy} reduced linear-velocity RMSE by 0.0185--0.0264~m/s across all four conditions. The only condition without a numerical reduction was RT-F-0.10, where its velocity RMSE was 0.0017~m/s higher than that of PID.

\textbf{Attitude tracking.}
\emph{Full Policy} reduced attitude RMSE in six of the eight conditions, with reductions of 0.28--13.11$^\circ$. The exceptions were RT-F-0.25 and SL-S-0.25, where its attitude RMSE was higher by 1.74$^\circ$ and 0.41$^\circ$, respectively.

\subsection{Ablations}

\begin{figure}[t]
\centering
\includegraphics[width=\columnwidth]{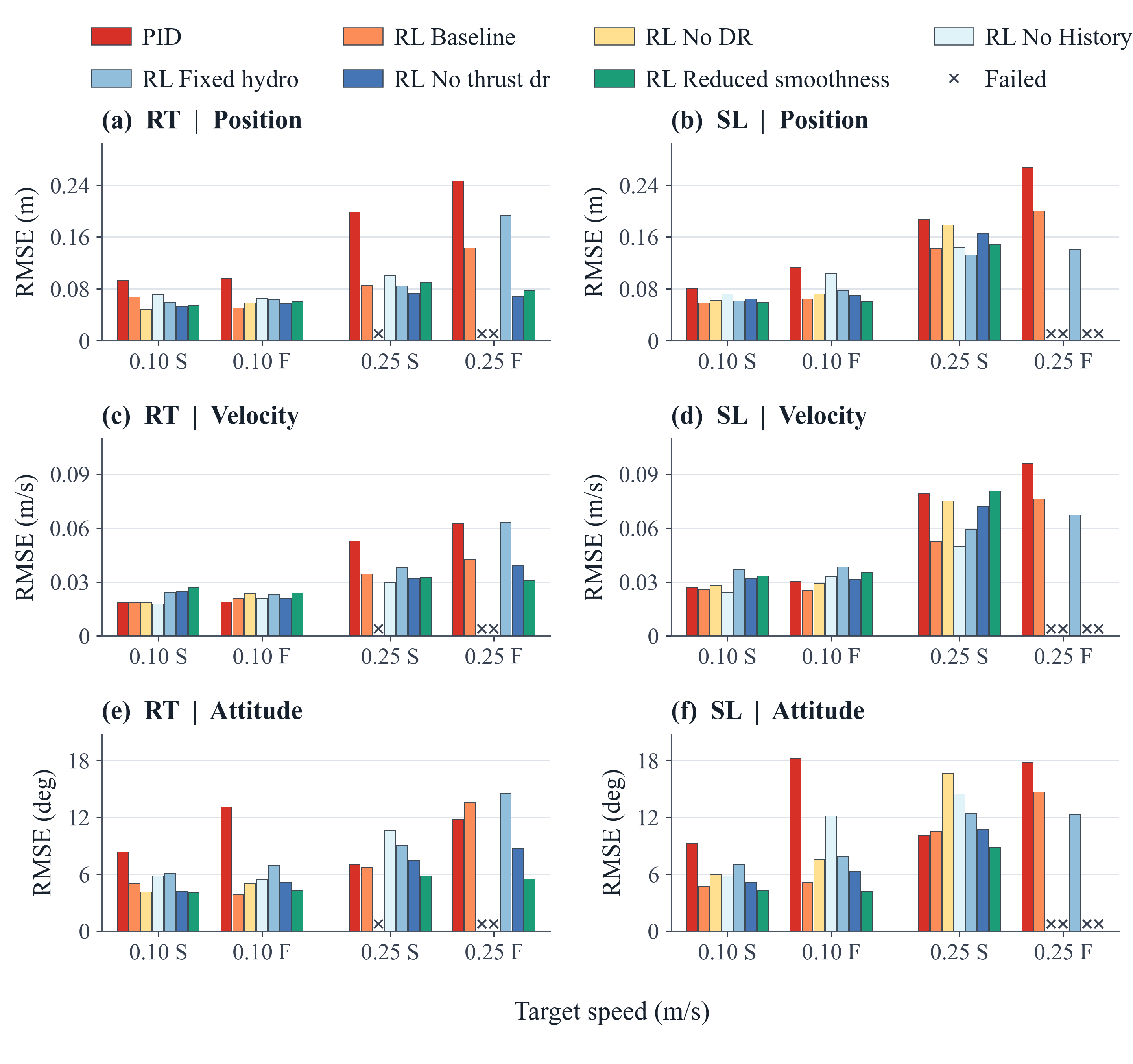}
\caption{Tracking RMSE and completion for PID, \emph{Full Policy}, and the five learned ablations in the available physical trials. Each controller--condition cell contains one deployment. Failed trials are marked and excluded from completed-trial RMSE comparisons.}
\label{fig:pid_rl_comparison}
\end{figure}

Figure~\ref{fig:pid_rl_comparison} reports the tracking and completion results used in the following ablation comparisons.

\textbf{Temporal history.}
\emph{No History} increased position RMSE in all six completed conditions and failed both \SI{0.25}{m/s} conditions with generator-induced flow. The effect was strongest under increased motion-dependent loading and external disturbance. This pattern is consistent with recent state--action context providing information about otherwise unobserved vehicle--flow and actuator dynamics.

\textbf{Domain randomization.}
\emph{No DR} achieved lower RMSE in the least demanding RT-S-0.10 condition (4.80 versus 6.71~cm) and failed three \SI{0.25}{m/s} trials, including RT-S-0.25 without generator-induced flow. The recorded pattern is consistent with specialization to the nominal training model and reduced tolerance to mismatch as motion demand increases. The still-water failure also shows that the observed difference is not limited to rejection of generator-induced flow.

\textbf{Thruster randomization.}
\emph{No Thrust DR} achieved lower RMSE in three racetrack conditions, including RT-F-0.25 (6.77 versus 14.27~cm), and failed SL-F-0.25. In RT-F-0.25, it produced a command-variation rate higher by a factor of 2.52 and a 3.5\% larger $U_2$. The racetrack results are consistent with specialization to the nominal thrust map, whereas the SL-F-0.25 failure indicates reduced robustness in the recorded coupled-motion and flow condition.

\textbf{Smoothness regularization.}
\emph{No Smoothness} increased $C_{\mathrm{TV},10}$ by a factor of 2.98--4.53 across the four completed racetrack conditions. In RT-F-0.25, it achieved lower RMSE and lower $U_2$ together with a command-variation rate higher by a factor of 3.69. The recorded comparisons show that the regularizer primarily shapes the temporal structure of the control signal; its effect on tracking error and command magnitude is condition dependent.

\textbf{Hydrodynamic coefficient treatment.}
\emph{Fixed Hydroparameters} completed all eight conditions and achieved lower RMSE than \emph{Full Policy} in four. It produced larger $U_2$ and $C_{\mathrm{TV},10}$ in every available command comparison. Instantaneous velocity-dependent damping did not enlarge the observed completion envelope. In the recorded comparisons, \emph{Full Policy} instead used lower-magnitude and less rapidly varying commands.

Taken together, the observed ablation patterns support distinct interpretations of the training components. Temporal history is associated with completion under partial observability, dynamics and thruster randomization with tolerance to model mismatch, smoothness regularization with reduced temporal command variation, and instantaneous velocity-dependent damping with lower command magnitude and variation rather than a larger observed completion set.

\begin{figure}[h]
\centering
\includegraphics[width=\columnwidth]{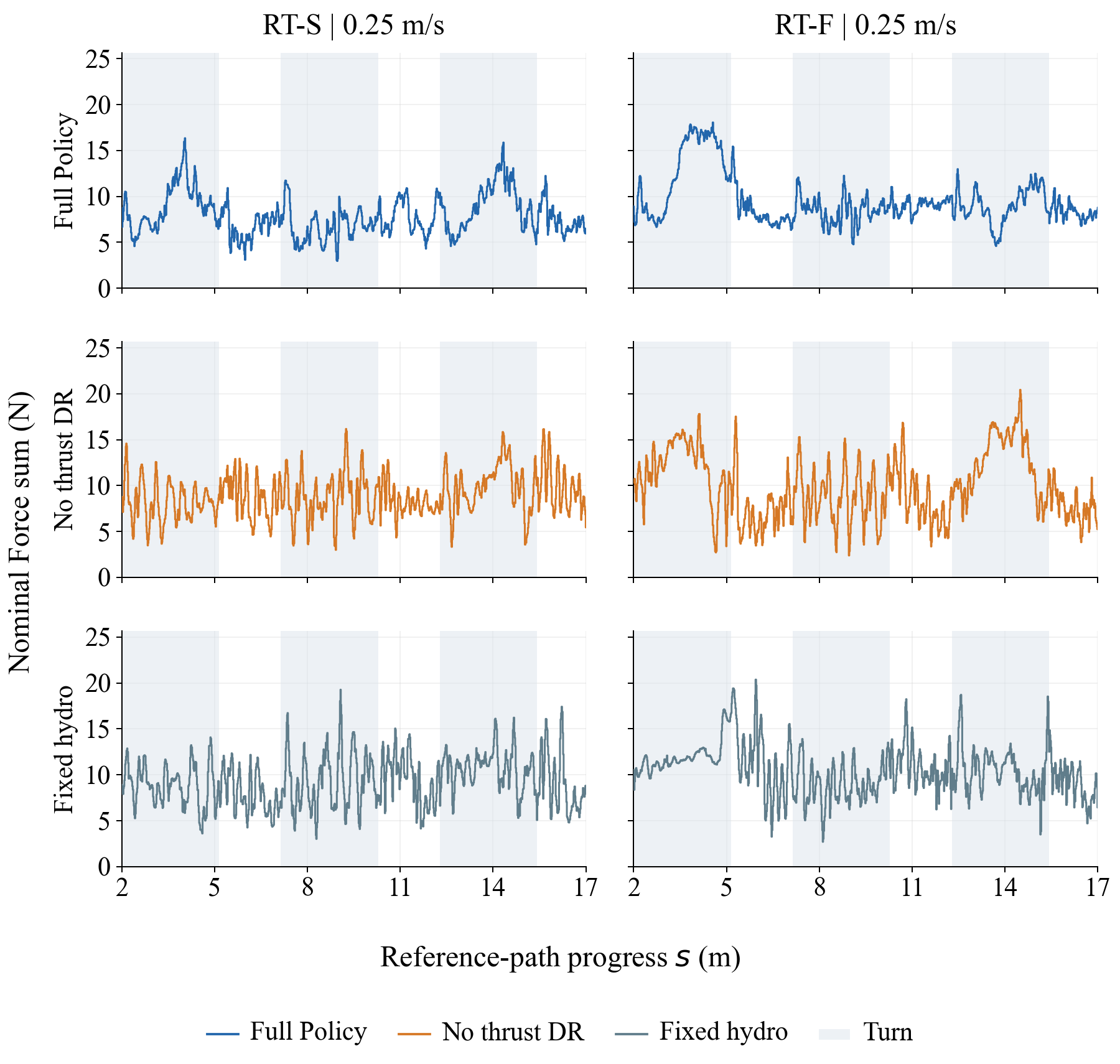}
\caption{Command-derived nominal-force profiles along the \SI{0.25}{m/s} racetrack in still water (left) and generator-induced flow (right). Rows show \emph{Full Policy}, \emph{No Thrust DR}, and \emph{Fixed Hydroparameters}. Curves show the sum of the eight nominal thruster-force magnitudes reconstructed from the native held commands without smoothing; shaded bands indicate turns.}\label{fig:stability_force_traces}
\end{figure}

Considered together with the tracking results in Fig.~\ref{fig:pid_rl_comparison}, these results show that \emph{Full Policy} achieves lower temporal control variation without sacrificing tracking accuracy.

\subsection{Nominal Force Analysis}
For physical interpretation, the static actuator map converts the recorded held commands to nominal body-frame thruster forces $\widehat{\vect{F}}_{i,b}(t)$. Under the conventional approximately quadratic thrust--speed and cubic power--speed relations for marine propellers, propulsive power scales approximately as $|F|^{3/2}$~\cite{fossen2021handbook}. We therefore define the propulsive-energy proxy

\begin{equation}
J_E=\int_{\mathcal{I}_F}
\sum_{i=1}^{8}
\|\widehat{\vect{F}}_{i,b}(t)\|_2^{3/2}\,dt,
\end{equation}
where $\mathcal{I}_F$ contains the valid force-reconstruction intervals.

\begin{figure}[h]
\centering
\includegraphics[width=\columnwidth]{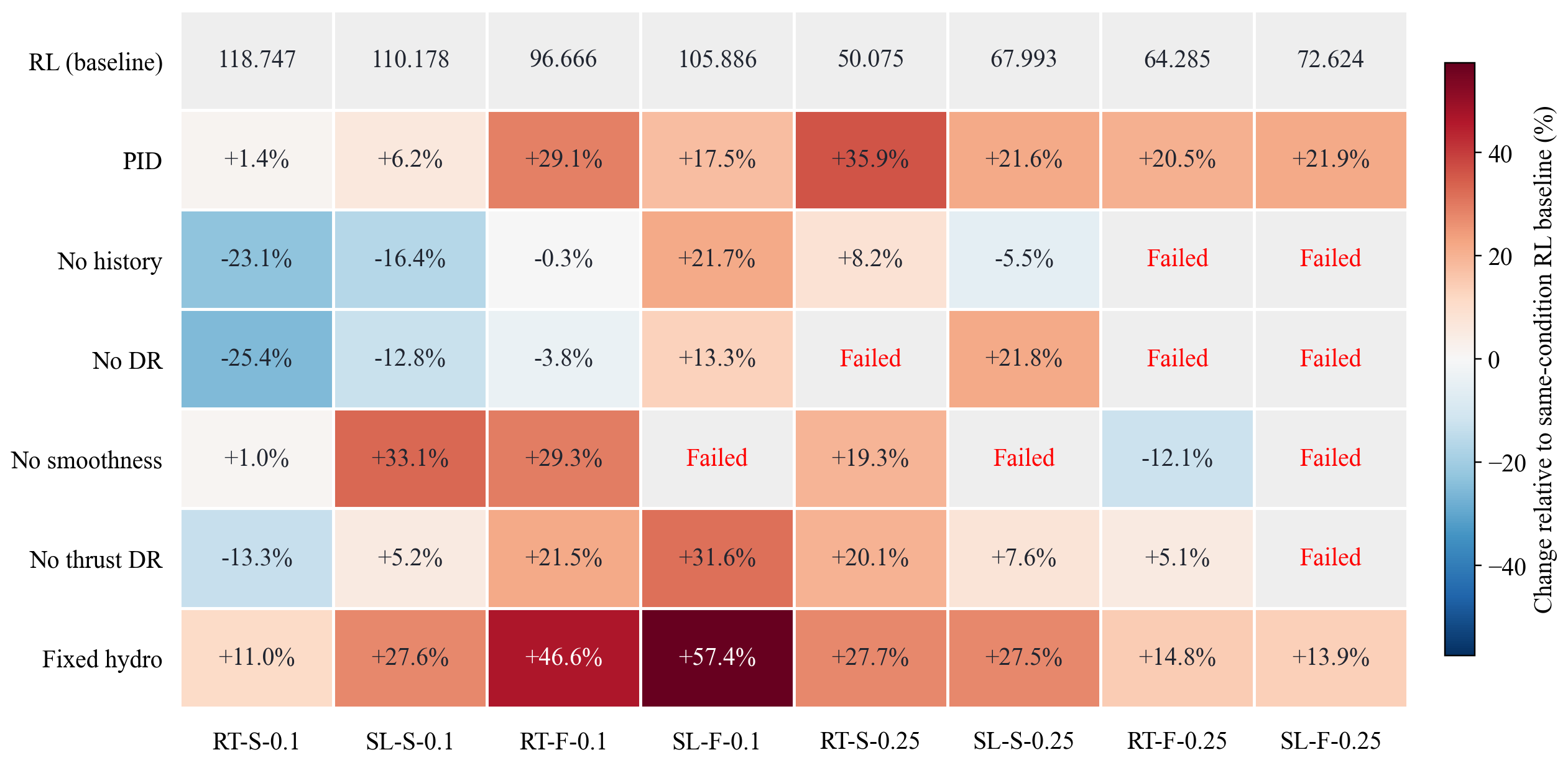}
\caption{Propulsive-energy proxy $J_E$. Normalization is performed separately within each condition using the \emph{Full Policy} value; normalized values are not compared across speeds.}
\label{fig:energy_proxy}
\end{figure}

Figure~\ref{fig:energy_proxy} reports this metric. Across the six PID--Full Policy comparisons with matching limits, \emph{Full Policy} had a smaller $J_E$ in all six, with PID exceeding it by 1.4--35.9\%.

\section{Conclusion}

This work demonstrates sim-to-real direct-thruster reinforcement learning for underwater trajectory tracking under coupled motion and spatially nonuniform flow. Within the recorded physical trials, one policy achieved lower position RMSE than a tuned fixed-gain PID baseline across all eight trajectory--flow--speed combinations. It also produced lower command-derived propulsive-energy proxy values in all six comparisons with matching actuation limits.

The physical ablations provide descriptive evidence for the roles of the main training components. Removing temporal history or dynamics randomization reduced completion in demanding recorded conditions, and removing temporal smoothness regularization substantially increased command variation. The instantaneous velocity-dependent damping treatment affected command magnitude and temporal behavior but did not enlarge the observed completion set.

The evaluation covers one vehicle, one pool, two trajectory families, two speeds, and one generator-induced flow configuration. Each reported controller--condition cell contains one physical trial, and each learned variant is represented by one deployed training seed; run-to-run and seed-to-seed variability is therefore not estimated. The reported tracking errors also include onboard state-estimation error. Future work will add repeated physical trials and independently trained seeds, broaden the operating conditions, use an independent localization reference, and evaluate richer hydrodynamic models and longer-horizon temporal policies.

\bibliographystyle{IEEEtran}
\bibliography{references}

\end{document}